\pdfoutput=1
\documentclass[11pt]{article}

\usepackage[margin=1.0in]{geometry}
\usepackage[utf8]{inputenc}
\usepackage[T1]{fontenc}
\usepackage{lmodern}
\usepackage{microtype}
\usepackage{amsmath,amssymb,amsthm}
\usepackage{booktabs}
\usepackage{multirow}
\usepackage{graphicx}
\usepackage{xcolor}
\usepackage[numbers,sort&compress]{natbib}
\usepackage{tikz}
\usetikzlibrary{arrows.meta,positioning,fit,backgrounds,shapes.geometric}
\usepackage{caption}
\usepackage{hyperref}

\hypersetup{
  colorlinks=true,
  breaklinks=true,
  linkcolor=blue!60!black,
  citecolor=green!45!black,
  urlcolor=blue!65!black,
  pdftitle={ChromaMirror-Hub and CycleARC: Geometric, Chromatic, and Forward-Inverse Inductive Biases for Pure-Scratch Visual Abstract Reasoning},
  pdfauthor={Harish Santhanalakshmi Ganesan}
}

\newtheorem{proposition}{Proposition}

\newcommand{\R}{\mathbb{R}}

\newcommand{\ind}{\mathbb{I}}
\newcommand{\Dfour}{D_4}
\newcommand{\Sten}{S_{10}}

\title{\textbf{ChromaMirror-Hub and CycleARC: Geometric, Chromatic, and Forward--Inverse Inductive Biases for Pure-Scratch Visual Abstract Reasoning}}

\author{
  \textbf{Harish Santhanalakshmi Ganesan} \\
  Independent Researcher \\
  \texttt{harishsg99@gmail.com} \\
  \url{https://github.com/harishsg993010/chromamirror-arc}
}

\date{December 14, 2026}

\begin{document}
\maketitle

\begin{abstract}
Pure-neural models trained from scratch on ARC-AGI-1 and ARC-AGI-2 offer a compact alternative to frontier LLMs, yet single-grid task-token models hide hundreds of millions of per-puzzle embedding parameters and overfit few-shot demos, while generic Transformers lack geometric reflection priors, cross-pair color equivariance, and bidirectional verification.
We introduce \textbf{ChromaMirror-Hub + CycleARC}, a pure-scratch ($29.4\text{M}$ parameters; zero pretrained LLM weights, DSL, or puzzle-ID table) multi-pair Hub-and-Spoke looped autoregressive Transformer with three hardware-native innovations:
(1)~\textbf{4D HeadSplit-MirrorRoPE} ($0$ extra params), retaining full-resolution 2D translation RoPE on $H-2$ heads while dedicating one head to \emph{Mirror Anti-RoPE} ($0.00\times 10^0$ phase error on arbitrary-size reflections and $180^\circ$ rotations) and one to \emph{Scale-Normalized Fractional RoPE};
(2)~\textbf{Cross-Pair FlashColor-QK} ($\text{head\_dim}=64$), packing 10-dim color one-hot plus tie-safe background/foreground indicators into $Q$ and $K$ inside native FlashAttention-2 ($\mathcal{O}(L)$ memory) across self- and cross-attention for Layer-1 $\Sten$-equivariant matching; and
(3)~\textbf{CycleARC} ($0$ extra params), reusing one reserved direction token to train the same weights jointly on forward ($X \to Y$) and inverse ($Y \to X$) synthesis and reranking via 8-view $\Dfour$ forward--inverse \textsc{CycleScore}.
Under a zero-leakage protocol stripping $376$ raw ARC-AGI-2 train / ARC-AGI-1 eval overlaps, compute-matched 30-minute H100 ablations yield $+7.5\%$ from MirrorRoPE and $+15.0\%$ with FlashColor-QK ($25.0\% \to 40.0\%$ on \texttt{arc1\_diag40}).
Trained for $6.63$ H100-hours, dual-checkpoint \textbf{ChromaMirror-Hub + CycleARC} reaches \textbf{71.50\% official pair pass@2} (\textbf{71.25\%} task, 285/400; 78.25\% oracle) on ARC-AGI-1 and \textbf{11.81\% pair} (\textbf{10.83\%} task, 13/120; 15.83\% oracle) on ARC-AGI-2.
We also report complete negative results and L2-SP + pseudo-demo cures for $67.3\text{M}$ scaling overfitting.
\end{abstract}

\section{Introduction}

The Abstraction and Reasoning Corpus (\textbf{ARC-AGI-1}~\cite{chollet2019measure} and \textbf{ARC-AGI-2}~\cite{chollet2025arcagi2}) measures fluid intelligence: inferring an unseen algorithmic grid transformation from only $2$--$5$ input--output demonstration pairs and executing it exactly on a novel test input.
While frontier commercial reasoning models and agentic harnesses have saturated ARC-AGI-1 and surpassed $90\%$ on ARC-AGI-2 semi-private sets~\cite{chollet2026arcprize2025,vahdati2026survey}, a parallel scientific question remains central to Chollet's skill-acquisition efficiency thesis: \emph{what architectural inductive biases and test-time verification mechanisms allow compact neural networks trained purely from scratch on ARC puzzles---without pretrained language models or hand-crafted domain-specific languages (DSLs)---to generalize on unseen compositional tasks?}

Recent pure-scratch approaches fall broadly into two architectural paradigms.
The first, \emph{single-grid recursive and vision models}---including HRM~\cite{wang2025hrm}, TRM~\cite{jolicoeur2025trm}, URM~\cite{gao2025urm}, VARC~\cite{hu2025varc}, LoopViT~\cite{shu2026loopvit}, TraceViT~\cite{liu2026tracevit}, LoopSight~\cite{wang2026loopsight}, and CHARM~\cite{zhao2026charm}---process one grid at a time and encode task identity via learned per-puzzle embedding tokens fit by gradient descent.
As diagnosed by \citet{royeazar2025trmanalysis} and \citet{zhao2026charm}, this paradigm hides massive parameter capacity inside sparse puzzle-ID lookup tables ($430\text{M}$--$674\text{M}$ parameters in TRM/HRM/full-table CHARM) and forces few-shot test-time training (TTT) to compress multi-step compositional rules entirely into blind task vectors, often driving training demo loss to $<10^{-4}$ while failing exact generalization.
The second paradigm, \emph{multi-pair in-context autoregressive Transformers} such as Looped mdlARC~\cite{vakde2026mdlarc}, conditions directly on demonstration pairs in context, avoiding puzzle-ID tables and enabling joint pixel-to-pixel autoregressive modeling that eliminates independent per-pixel argmax errors.

Yet standard multi-pair Transformers still lack three structural priors fundamental to ARC puzzles:
\begin{enumerate}
  \item \textbf{Geometric reflection and scale alignment:} Standard 2D rotary embeddings (RoPE)~\cite{su2024roformer} encode translation offsets $(r_j - r_i, c_j - c_i)$, making reflectional symmetry $(r_i + r_j = H-1)$ and multi-scale coordinate alignment $(r_i/H_{\text{in}} = r_j/H_{\text{out}})$ non-linear functions of absolute position across variable grid dimensions.
  \item \textbf{Hardware-native cross-pair chromatic equivariance:} ARC color labels $\{0,\dots,9\}$ carry no fixed semantic identity across tasks; rules depend on \emph{same-color} equivalence across demonstration inputs, demonstration outputs, and test inputs ($\Sten$ permutation symmetry). Computing explicit pairwise color biases via materialized $[B, H, L, L]$ masks breaks FlashAttention-2~\cite{dao2023flashattention2} $\mathcal{O}(L)$ memory efficiency, whereas Layer-0 color-frequency rank embeddings (\texttt{RankColorEmb}) suffer catastrophic test-time flips whenever a test grid inverts two colors' frequency order relative to its demos.
  \item \textbf{Pure-neural verification beyond forward likelihood:} Program-synthesis agents verify candidate hypotheses by executing them on demonstrations. Pure-neural autoregressive models typically rank candidates solely by forward log-likelihood $\log P_{\text{fwd}}(\hat{Y} \mid X_{\text{test}}, D)$, which can assign high probability to a 1-pixel hallucination that violates structural invertibility or demo consistency.
\end{enumerate}

We address all three gaps simultaneously with \textbf{ChromaMirror-Hub + CycleARC}, a $29.4\text{M}$-parameter pure-scratch multi-pair Hub-and-Spoke looped Transformer. Our contributions are:
\begin{itemize}
  \item \textbf{4D HeadSplit-MirrorRoPE ($0$ extra parameters):} Rather than splitting every head (which halves translation resolution and hurts accuracy), we keep full-resolution 2D translation RoPE on $H-2$ heads while dedicating Head $H-2$ to \emph{Mirror Anti-RoPE} and Head $H-1$ to \emph{Scale-Normalized Fractional RoPE}, with zero target-dimension leakage on the test output plane. We prove exact zero phase error on arbitrary-size reflections and $180^\circ$ rotations (verified to $0.00\times 10^0$ on H100) and demonstrate a $+7.5\%$ strict-superset gain on \texttt{arc1\_diag40}.
  \item \textbf{Cross-Pair FlashColor-QK (exact $\text{head\_dim}=64$):} We exploit the rank-10 factorization $\ind[c_i = c_j] = \mathbf{e}_{c_i}^\top \mathbf{e}_{c_j}$ to pack $10$ exact color one-hot channels plus tie-safe dominant-background and foreground indicators directly into $Q$ and $K$ inside native FlashAttention-2 across both intra-pair self-attention and Hub-to-Spoke cross-attention. In compute-matched 30-minute H100 ablations, this yields a $+15.0\%$ jump over the Hub baseline ($25.0\% \to 40.0\%$) with \emph{fewer} parameters ($29.4\text{M}$ vs.\ $31.0\text{M}$) and $23\%$ fewer optimizer steps.
  \item \textbf{CycleARC Zero-Parameter Forward--Inverse Verifier:} Reusing a single reserved token (\texttt{HUB\_TASK\_REG = 15}) as a direction flag enables \texttt{strict=True} warm-start fine-tuning of the \emph{exact same weights} on $70\%$ forward / $30\%$ inverse tasks and dual-direction leave-one-demo-out TTT. Reranking top-28 AR/DFS/multi-pixel posterior repair candidates with 8-view $\Dfour$ forward--inverse \textsc{CycleScore} adds $+1.50\%$ net ($7$ gained vs.\ $1$ lost) over forward-only symmetry log-likelihood on full 400-task ARC-AGI-1 at zero extra parameter cost.
  \item \textbf{Strict Zero-Leakage Empirical Study \& Complete Negative Results:} After removing $376$ overlapping tasks between raw ARC-AGI-2 train and ARC-AGI-1 eval, our $29.4\text{M}$ Dual-Checkpoint Multi-Snapshot \textbf{ChromaMirror-Hub + CycleARC} ($6.63$ H100-hours total pretraining) reaches \textbf{71.50\% official pair pass@2} (\textbf{71.25\%} task pass@2, 285/400; \textbf{78.25\%} oracle) on ARC-AGI-1 and \textbf{11.81\% official pair pass@2} (\textbf{10.83\%} task pass@2, 13/120; \textbf{15.83\%} oracle) on ARC-AGI-2. We also document every failed mechanism and diagnose the $67.3\text{M}$ scaling overfitting regime and its L2-SP + verified pseudo-demo cure.
\end{itemize}

\section{Related Work}

\paragraph{Pure-Scratch Recursive, Looped, and Vision Models.}
A rapidly growing body of work investigates compact neural architectures trained from scratch on ARC-AGI without pretrained LLMs.
\textbf{HRM}~\cite{wang2025hrm} ($27\text{M}$ core $+ {\sim}538\text{M}$ puzzle embeddings) and \textbf{TRM}~\cite{jolicoeur2025trm} ($7\text{M}$ core $+ {\sim}430\text{M}$ puzzle embeddings) demonstrated that shallow weight-tied recursive networks with deep supervision can reach $40.3\%$ and $44.6\%$ on ARC-AGI-1 ($5.0\%$ and $7.8\%$ on ARC-AGI-2).
Subsequent refinements investigated simpler single-state EMA recursion (\textbf{STRM}~\cite{glass2026strm}, $50.0\%/8.3\%$), Mamba-2 hybrid operators~\cite{wang2026trmmamba} ($45.88\%$), loop-native attention residuals preventing ``latent overthinking'' (\textbf{InfiLoop}~\cite{li2026infiloop}, $49.1\%/13.6\%$ at $7\text{M}$), short convolutions with truncated BPTT (\textbf{URM}~\cite{gao2025urm}, $53.8\%/16.0\%$ pass@1), stabilized optimization recipes~\cite{shakhvalieva2026rrm} ($59.5\%/11.67\%$ at $13.6\text{M}$), and temporally coupled denoising recurrences (\textbf{Looped Flows}~\cite{suleymanzade2026loopedflows}, $58.8\%/12.2\%$).
Framing ARC explicitly as image-to-image translation on a $64\times 64$ canvas, \textbf{VARC}~\cite{hu2025varc} achieved $54.5\%/8.3\%$ ($18\text{M}$ ViT) and $60.4\%/11.1\%$ ($73\text{M}$ ViT+U-Net ensemble) via multi-run TTT; looped vision extensions pushed this further via entropy-based dynamic exit (\textbf{LoopViT}~\cite{shu2026loopvit}, $65.8\%/14.2\%$ at $18\text{M}$), grounded intermediate trace supervision (\textbf{TraceViT}~\cite{liu2026tracevit}, $67.8\%/24.3\%$), and decoupled Gated Prediction Memory (\textbf{LoopSight}~\cite{wang2026loopsight}, $69.6\%/16.0\%$ at $19\text{M}$).
Most recently, \textbf{CHARM}~\cite{zhao2026charm} compressed task-memory tables by $>90\%$ via Compositional Sparse Embeddings (CoSE, $512$ parameters per unseen puzzle) and introduced verified \texttt{Re-ARC2} generators, reaching $84.0\%$ on ARC-AGI-1 and $46.7\%$ on ARC-AGI-2 ($43\text{M}$--$57\text{M}$ total, $1.6\text{M}$--$2.4\text{M}$ steps).
In the multi-pair autoregressive regime without puzzle-ID tables, \textbf{Looped mdlARC v3}~\cite{vakde2026mdlarc} (2nd Place, ARC Prize 2026 Paper Awards) reached $70.25\%$ ($18.9\text{M}$ base) / $81.38\%$ (+Re-ARC) on ARC-AGI-1 and $37.08\%$ Kaggle public / $38.61\%$ private ($99.8\text{M}$) on ARC-AGI-2.
Zero-TTT and zero-pretraining extremes include \textbf{LPN}~\cite{macfarlane2024lpn} ($15.5\%$), \textbf{CompressARC}~\cite{liao2025compressarc} ($20.0\%$ with $76\text{K}$ parameters and zero pretraining), and \textbf{BDH-CQ}~\cite{engdahl2026bdhcq} ($29.5\%$ at $\$0.0007$/task).

\paragraph{Fine-Tuned Open LLMs, Test-Time Training, and Diagnostic Studies.}
Starting from pretrained open-weight LLMs ($4\text{B}$--$32\text{B}$), \textbf{TTT}~\cite{akyurek2024ttt} ($53.0\%$ alone, $61.9\%$ with BARC), \textbf{BARC}~\cite{li2024barc} ($56.75\%$ public), \textbf{MindsAI}~\cite{cole2025mindsai} ($58.0\%$ private), \textbf{SOAR}~\cite{pourcel2025soar} ($52.0\%$), and \textbf{ARChitects Product of Experts}~\cite{franzen2025poe} ($71.6\%$ public at $8\text{B}$) established test-time weight adaptation, DFS decoding, and multi-perspective likelihood scoring as core ARC-AGI primitives; \textbf{NVARC}~\cite{chollet2026arcprize2025} ($4\text{B}$ Qwen + $103\text{k}$ synthetic tasks) won ARC Prize 2025 at $24.03\%$ ARC-AGI-2 private.
Diagnostic studies highlight the compositional gap between high pixel accuracy and exact grid match~\cite{ingram2025affinity}, sensitivity to pretraining and TTT budgets~\cite{deliege2026budgets}, generation vs.\ selection bottlenecks~\cite{dwivedi2026missing}, and the promise of low-parameter task-embedding adaptation~\cite{deliege2026embedttt}.
Our work complements this literature by introducing FlashAttention-native geometric and cross-pair chromatic priors together with zero-parameter forward--inverse verification inside a compact multi-pair looped architecture.

\section{Method: ChromaMirror-Hub and CycleARC}

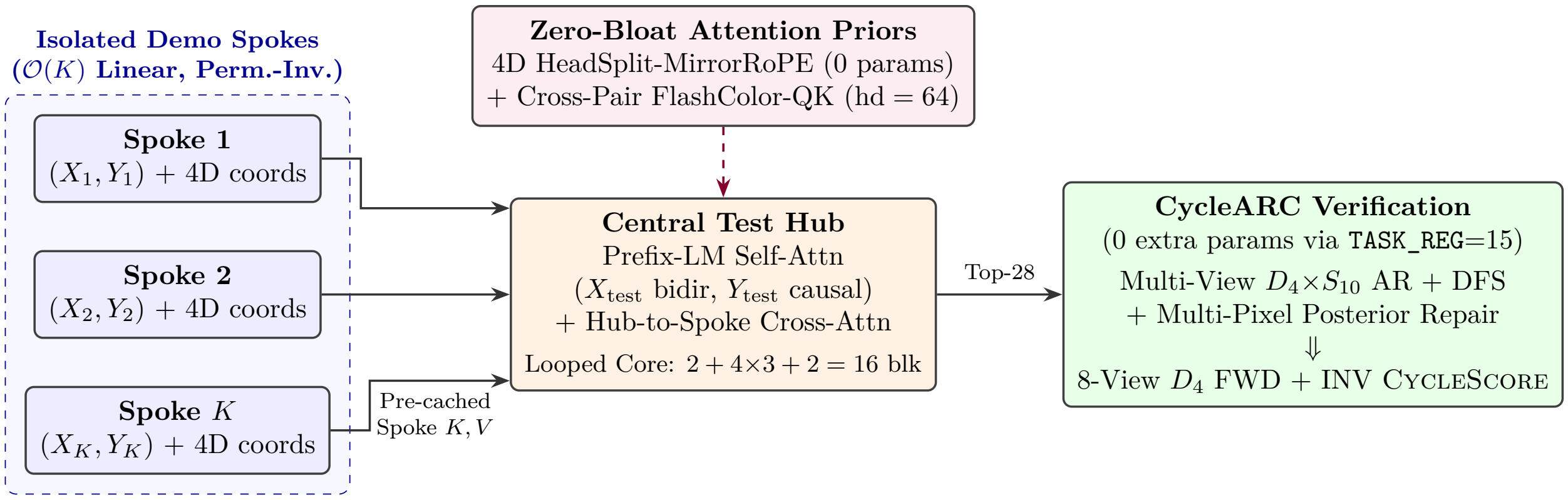
\begin{figure}[t]
\centering
\resizebox{\textwidth}{!}{%
\begin{tikzpicture}[
  font=\small,
  node distance=7mm and 11mm,
  box/.style={draw=black!75, rounded corners=3pt, thick, align=center, inner sep=5pt},
  spoke/.style={box, fill=blue!7, minimum width=3.1cm},
  hub/.style={box, fill=orange!11, minimum width=3.9cm},
  verify/.style={box, fill=green!9, minimum width=4.0cm},
  arr/.style={-{Stealth[length=2.4mm]}, thick, draw=black!80}
]
  \node[spoke] (d1) {\textbf{Spoke 1}\\$(X_1, Y_1)$ + 4D coords};
  \node[spoke, below=6mm of d1] (d2) {\textbf{Spoke 2}\\$(X_2, Y_2)$ + 4D coords};
  \node[spoke, below=6mm of d2] (dk) {\textbf{Spoke $K$}\\$(X_K, Y_K)$ + 4D coords};

  \begin{scope}[on background layer]
    \node[draw=blue!55!black, dashed, rounded corners=4pt, fill=blue!3, inner sep=7pt,
          fit=(d1)(d2)(dk), label={[font=\footnotesize\bfseries, text=blue!55!black, align=center]above:Isolated Demo Spokes\\($\mathcal{O}(K)$ Linear, Perm.-Inv.)}] (sbox) {};
  \end{scope}

  \node[hub, right=24mm of d2] (hub) {\textbf{Central Test Hub}\\Prefix-LM Self-Attn\\($X_{\text{test}}$ bidir, $Y_{\text{test}}$ causal)\\+ Hub-to-Spoke Cross-Attn\\[3pt]\footnotesize Looped Core: $2 + 4{\times}3 + 2 = 16$ blk};

  \node[box, fill=purple!7, above=9mm of hub, minimum width=4.6cm] (attn) {\textbf{Zero-Bloat Attention Priors}\\4D HeadSplit-MirrorRoPE ($0$ params)\\+ Cross-Pair FlashColor-QK ($\text{hd}=64$)};

  \node[verify, right=16mm of hub] (ver) {\textbf{CycleARC Verification}\\($0$ extra params via \texttt{TASK\_REG}=15)\\[3pt]Multi-View $\Dfour{\times}\Sten$ AR + DFS\\+ Multi-Pixel Posterior Repair\\$\Downarrow$\\8-View $\Dfour$ FWD + INV \textsc{CycleScore}};

  \draw[arr] (d1.east) -- ++(5mm,0) |- (hub.158);
  \draw[arr] (d2.east) -- (hub.west);
  \draw[arr] (dk.east) -- ++(5mm,0) |- (hub.202);
  \node[font=\scriptsize, align=center] at ([xshift=14.5mm, yshift=-15.5mm]d2.east) {Pre-cached\\Spoke $K,V$};
  \draw[arr, dashed, purple!70!black] (attn.south) -- (hub.north);
  \draw[arr] (hub.east) -- (ver.west) node[midway, above, font=\scriptsize] {Top-28};
\end{tikzpicture}%
}
\caption{\textbf{ChromaMirror-Hub + CycleARC architecture.} Each demonstration pair $(X_k, Y_k)$ is processed independently in parallel (enforcing exact demonstration-order permutation invariance and $\mathcal{O}(K)$ scaling), and its projected keys/values are cached once per episode. The central Test Hub attends bidirectionally over $X_{\text{test}}$, causally over $Y_{\text{test}}$, and cross-attends to all demo spokes in every block using \textbf{4D HeadSplit-MirrorRoPE} and \textbf{Cross-Pair FlashColor-QK}. At inference, candidate outputs from multi-view AR, DFS, and posterior repair are reranked by zero-parameter forward--inverse \textbf{CycleARC}.}
\label{fig:arch}
\end{figure}

Figure~\ref{fig:arch} summarizes the full pipeline. Below we detail each component and verify its exact mathematical properties.

\subsection{Compact 4D Grid Serialization and Hub-and-Spoke Looped Attention}
\label{sec:hub}

We use a minimal $16$-token vocabulary: pixel colors $0\dots 9$, \texttt{ROW\_END} ($10$), \texttt{GRID\_END} ($11$), \texttt{IN\_START} ($12$), \texttt{OUT\_START} ($13$), \texttt{PAD} ($14$), and a reserved direction token \texttt{HUB\_TASK\_REG} ($15$).
Any 2D grid $G \in \{0,\dots,9\}^{H \times W}$ is serialized losslessly into $H(W+1)+2$ tokens:
{\small
\begin{align*}
  \big[\,\texttt{START},\; &g_{0,0},\dots,g_{0,W-1},\texttt{ROW\_END},\;\dots, \\
  &g_{H-1,0},\dots,g_{H-1,W-1},\texttt{ROW\_END},\;\texttt{GRID\_END}\,\big],
\end{align*}}
paired with explicit 4D metadata $(r_t, c_t, p_t, H^{\text{ref}}_t, W^{\text{ref}}_t)$ denoting row, column, grid plane ($p_t \in \{\text{IN},\allowbreak\text{OUT},\allowbreak\text{PAD}\}$), and reference grid dimensions.
To guarantee \emph{zero target-dimension leakage} at test time, demonstration spokes use $(H^{\text{in}}_k, W^{\text{in}}_k)$ on plane $\text{IN}$ and $(H^{\text{out}}_k, W^{\text{out}}_k)$ on plane $\text{OUT}$ (both known at inference), whereas the Test Hub uses $(H^{\text{in}}_{\text{test}}, W^{\text{in}}_{\text{test}})$ as the reference frame on \emph{both} $X_{\text{test}}$ and $Y_{\text{test}}$ during training and inference.

\paragraph{Hub-and-Spoke Topology and Looped Core.}
Given $K$ demonstration pairs $\{(X_k, Y_k)\}_{k=1}^K$ and a test query $X_{\text{test}}$, concatenating all pairs into a flat sequence incurs quadratic $\mathcal{O}((KL)^2)$ attention cost and breaks permutation symmetry over demonstration ordering.
Instead, each block $b$ executes:
\begin{enumerate}
  \item \textbf{Isolated Spoke Self-Attention + SwiGLU FFN:} Each spoke $(X_k, Y_k)$ attends bidirectionally within itself in parallel across batch dimension $B \cdot K$, yielding linear $\mathcal{O}(K L^2)$ complexity and exact permutation invariance over demonstration order (verified to $3.73\times 10^{-7}$ max diff in \texttt{bf16}).
  \item \textbf{Hub Prefix-LM Self-Attention:} The Test Hub attends bidirectionally across the prefix $[\texttt{IN\_START}, X_{\text{test}}, \texttt{GRID\_END}, \texttt{OUT\_START}]$ and strictly causally over output tokens $Y_{\text{test}}$.
  \item \textbf{Hub-to-Spoke Cross-Attention + SwiGLU FFN:} Hub queries attend over the concatenated post-block spoke representations $[x^{(1)}_s; \dots; x^{(K)}_s]$ via RMSNorm-normalized cross-attention.
\end{enumerate}
The network comprises $N_{\text{pre}}=2$ prelude blocks, $N_{\text{core}}=4$ weight-tied core blocks looped $N_{\text{loops}}=3$ times with learned per-loop anchor injection $x \leftarrow x + \alpha_k x_{\text{anchor}} + e_k$ (for $k > 0$), and $N_{\text{coda}}=2$ coda blocks ($2 + 4 \times 3 + 2 = 16$ effective blocks).
With $d_{\text{model}}=512$, $H=8$ heads, $\text{head\_dim}=64$, and SwiGLU hidden width $1152$, \textbf{ChromaMirror-Hub} has \textbf{29.40M parameters} ($1.57\text{M}$ \emph{fewer} than the $30.97\text{M}$ Hub baseline without FlashColor-QK because Q/K projections shrink from $64$ to $52$ dims per head).
Because spoke states are independent of $Y_{\text{test}}$, all spoke keys and values across all $16$ effective layers are projected \emph{once} per episode, while the Hub supports mathematically exact incremental KV-caching across all blocks and loop iterations (verified to $4.84\times 10^{-7}$ max logit discrepancy at $K_{\text{loops}}=3$ on left-padded non-square batches).
Compiling prelude, core, and coda as three separate \texttt{torch.compile(..., dynamic=True)} stages compiles in ${\sim}30\text{s}$ and reuses identical kernels across bucketed sequence lengths ($256, 512, 1024, 1920$) and arbitrary loop counts.

\subsection{4D HeadSplit-MirrorRoPE (Zero Extra Parameters)}
\label{sec:mirrorrope}

Let $\mathbf{R}(\phi) \in \R^{d_r \times d_r}$ denote the standard block-diagonal 2D rotary matrix parameterized by row-coordinate frequencies $\omega_m = 100^{-2m/d_r}$ and column-coordinate frequencies $\omega_n = 100^{-2n/d_c}$.
In preliminary single-grid experiments (Section~\ref{sec:negatives}), splitting reflection channels across \emph{all} heads halved spatial translation resolution and degraded ARC-AGI-1 accuracy by $-2.5\%$.
\textbf{4D HeadSplit-MirrorRoPE} resolves this trade-off cleanly by partitioning the $H$ attention heads into three geometric roles:
\begin{align}
  \text{Heads } 0,\dots,H{-}3 \text{ (Trans.):}\quad
    &\tilde{q}_i = \mathbf{R}(r_i, c_i)\, q_i, \qquad \tilde{k}_j = \mathbf{R}(r_j, c_j)\, k_j, \\
  \text{Head } H{-}2 \text{ (Mirror):}\quad
    &\tilde{q}_i = \mathbf{R}(r_i, c_i)\, q_i, \qquad \tilde{k}_j = \mathbf{R}(H^{\text{ref}}_j{-}1{-}r_j,\; W^{\text{ref}}_j{-}1{-}c_j)\, k_j, \\
  \text{Head } H{-}1 \text{ (Fractional):}\quad
    &\tilde{q}_i = \mathbf{R}_{64}\!\left(\tfrac{16\,r_i}{\tilde{H}_i},\tfrac{16\,c_i}{\tilde{W}_i}\right) q_i, \quad
     \tilde{k}_j = \mathbf{R}_{64}\!\left(\tfrac{16\,r_j}{\tilde{H}_j},\tfrac{16\,c_j}{\tilde{W}_j}\right) k_j,
\end{align}
where $\tilde{H}_i = \max(H^{\text{ref}}_i - 1, 1)$, $\tilde{W}_i = \max(W^{\text{ref}}_i - 1, 1)$, and $\mathbf{R}_{64}$ uses rotary base $64.0$.
We also add a zero-initialized linear projection of normalized boundary distances $[r_i/30,\allowbreak\, (H^{\text{ref}}_i{-}1{-}r_i)/30,\allowbreak\, c_i/30,\allowbreak\, (W^{\text{ref}}_i{-}1{-}c_i)/30]$ ($2{,}048$ parameters) to valid pixel embeddings.

\begin{proposition}[Exact Arbitrary-Dimension Reflection Alignment]
\label{prop:mirror}
In Head $H{-}2$ (Mirror Anti-RoPE), the rotary inner product between query position $(r_i, c_i)$ and key position $(r_j, c_j)$ on a grid of arbitrary dimensions $(H^{\text{ref}}, W^{\text{ref}})$ depends solely on the reflection residual $(r_i + r_j - (H^{\text{ref}}{-}1),\; c_i + c_j - (W^{\text{ref}}{-}1))$.
In particular, whenever $(r_j, c_j) = (H^{\text{ref}}{-}1{-}r_i,\; W^{\text{ref}}{-}1{-}c_i)$ (exact $180^\circ$ mirror pair), the relative rotary phase is identically zero across all frequency bands, independent of $H^{\text{ref}}$ and $W^{\text{ref}}$; similarly, the row or column sub-blocks achieve identically zero phase under horizontal or vertical reflections.
\end{proposition}
\begin{proof}
By orthogonality of $\mathbf{R}$,
\begin{align*}
  \tilde{q}_i^\top \tilde{k}_j
  &= q_i^\top \mathbf{R}(r_i, c_i)^\top \mathbf{R}(H^{\text{ref}}{-}1{-}r_j,\, W^{\text{ref}}{-}1{-}c_j) k_j \\
  &= q_i^\top \mathbf{R}\!\big((H^{\text{ref}}{-}1)-(r_i{+}r_j),\; (W^{\text{ref}}{-}1)-(c_i{+}c_j)\big) k_j.
\end{align*}
At $r_i + r_j = H^{\text{ref}}-1$ and $c_i + c_j = W^{\text{ref}}-1$, the argument vanishes and $\mathbf{R}(0,0) = I$.
\end{proof}

Similarly, Head $H{-}1$ aligns fractional coordinates $(r_i/\tilde{H}_i, c_i/\tilde{W}_i)$ across cropped, tiled, and $2\times/3\times$-scaled grids without introducing any extra parameters or breaking FlashAttention-2 compatibility.

\subsection{Cross-Pair Flash-Native FlashColor-QK}
\label{sec:flashcolor}

ARC rules frequently require matching pixels of the same color across separate grids (e.g., copying a color-coded legend from a demonstration output to a test input) while remaining invariant to arbitrary permutations $\pi \in \Sten$ of color indices.
Adding a learned pairwise bias tensor $B_{ij} = \beta_h \ind[c_i = c_j]$ directly inside softmax materializes an $\mathcal{O}(B H L^2)$ attention bias mask, forfeiting FlashAttention-2's fused SRAM kernel.
Instead, we pack exact chromatic indicators into the last $12$ dimensions of each $64$-dimensional head while retaining $d_c = \text{head\_dim} - 12 = 52$ learned rotary QK dimensions.

For any sequence token $t$ with color $c_t \in \{0,\dots,9\}$ (zero vector for special tokens), define the $12$-dimensional chromatic key feature $\mathbf{f}_t = [\,\mathbf{e}_{c_t} \in \R^{10},\; \ind_{\text{bg}}(t),\; \ind_{\text{fg}}(t)\,] \in \R^{12}$, where the dominant background color $c_{\text{bg}}$ is computed in a \emph{tie-safe} manner (if the top-2 most frequent pixel colors tie in count, $c_{\text{bg}} = -1$ and $\ind_{\text{bg}}(t)=0$ everywhere, preserving exact $\Sten$ equivariance) and \emph{causally} on the Test Hub strictly from $X_{\text{test}}$ pixels.
For head $h$ with learned scalar gates $(\beta^{\text{col}}_h, \beta^{\text{bg}}_h, \beta^{\text{fg}}_h)$ initialized to $0$, we construct the augmented query and key vectors:
\begin{align}
  q^{(h)}_i &= \Big[\,\sqrt{\tfrac{d}{d_c}}\,\tilde{q}^{(h)}_{c,i},\;\; \sqrt{d}\,\beta^{\text{col}}_h\,\mathbf{e}_{c_i},\;\; \sqrt{d}\,\beta^{\text{bg}}_h,\;\; \sqrt{d}\,\beta^{\text{fg}}_h\,\Big] \in \R^{64}, \label{eq:fcq}\\
  k^{(h)}_j &= \Big[\,\tilde{k}^{(h)}_{c,j},\;\; \mathbf{e}_{c_j},\;\; \ind_{\text{bg}}(j),\;\; \ind_{\text{fg}}(j)\,\Big] \in \R^{64}, \label{eq:fck}
\end{align}
where $d = \text{head\_dim} = 64$.

\begin{proposition}[Exact FlashAttention-2 Chromatic Affinity]
\label{prop:flashcolor}
Evaluating standard scaled dot-product attention $\langle q^{(h)}_i, k^{(h)}_j \rangle / \sqrt{d}$ on~\eqref{eq:fcq}--\eqref{eq:fck} yields
\begin{equation}
  \frac{\langle q^{(h)}_i, k^{(h)}_j \rangle}{\sqrt{d}}
  \;=\; \frac{\langle \tilde{q}^{(h)}_{c,i}, \tilde{k}^{(h)}_{c,j} \rangle}{\sqrt{d_c}}
  \;+\; \beta^{\text{col}}_h\,\ind[c_i = c_j]
  \;+\; \beta^{\text{bg}}_h\,\ind_{\text{bg}}(j)
  \;+\; \beta^{\text{fg}}_h\,\ind_{\text{fg}}(j),
\end{equation}
which executes exact $\Sten$-invariant same-color, background, and foreground attention biases inside standard $\text{head\_dim}=64$ FlashAttention-2 with $\mathcal{O}(L)$ memory and zero materialized bias tensors.
\end{proposition}

Crucially, applying Proposition~\ref{prop:flashcolor} inside \emph{Hub-to-Spoke Cross-Attention} allows every test-grid pixel to attend directly to all same-color pixels across every demonstration input and output in \emph{Layer~1}.
Equally important, we deliberately \emph{omit} Layer-0 color-frequency rank embeddings (\texttt{RankColorEmb}) and prototype readouts; as our controlled single-grid ablations show (Section~\ref{sec:negatives}), frequency-rank embeddings induce a severe test-time inversion failure whenever color frequencies swap between demonstrations and test grids.

\subsection{CycleARC: Zero-Parameter Forward--Inverse Verification}
\label{sec:cyclearc}

Autoregressive neural solvers can still fail by $1$--$3$ stray pixels when ranking candidates solely by forward log-likelihood.
\textbf{CycleARC} adds a bidirectional neural verifier using \emph{zero additional parameters}.
Because our vocabulary already reserves \texttt{HUB\_TASK\_REG = 15}, any pretrained forward checkpoint loads with \texttt{strict=True} and is fine-tuned on a dual-direction mixture:
\begin{itemize}
  \item \textbf{Forward episodes ($70\%$):} Standard spokes $\{(X_k, Y_k)\}$ and hub $(X_{\text{test}} \to Y_{\text{test}})$, preserving zero distribution shift from forward pretraining.
  \item \textbf{Inverse episodes ($30\%$):} Prepend \texttt{HUB\_TASK\_REG} to every spoke and hub prefix and swap inputs and outputs, training the same weights to reconstruct $X_{\text{test}}$ from $(Y_{\text{test}}, \{(Y_k, X_k)\}_{k=1}^K)$.
\end{itemize}
During test-time training (TTT), each unseen task's demonstrations are adapted via leave-one-demo-out episodes under a $75\%$ forward / $25\%$ inverse mixture, simultaneously adapting both directions while increasing effective demo supervision.

\subsection{Test-Time Search, Multi-Pixel Posterior Repair, and CycleScore}
\label{sec:inference}

For each unseen test query $X_{\text{test}}$ (after per-task AdamW TTT), we generate a rich candidate pool and verify it in three stages:
\begin{enumerate}
  \item \textbf{Syntactically Constrained Multi-View AR Decoding:} Across $V$ dihedral and color-permutation views ($g \in \Dfour$, $\pi \in \Sten$), we decode $Y_{\text{test}}$ greedily from the exact KV-cache while masking invalid syntax tokens (forbidding empty rows/grids, mid-row \texttt{GRID\_END}, dimensions $>30$, and enforcing exact rectangular width once Row~0 ends). Each predicted grid and its per-pixel log-probability tensor $\log P_v(y_{r,c})$ are inverted back to canonical coordinates.
  \item \textbf{Uncertainty-Triggered DFS \& Multi-Pixel Posterior Repair:} Starting from the top majority-voted grid, we perform causal KV-cache depth-first branching at up to $b$ positions where a valid runner-up token has probability $\ge p_{\min}$ (e.g., $b=2, p_{\min}=0.06$ in dual-checkpoint eval). In parallel, we average canonical pixel log-probabilities across all views sharing the consensus shape $(H, W)$ to form the pixel-posterior consensus grid $\hat{Y}^{\text{post}}$, and generate $1$-, $2$-, and $3$-pixel joint disagreement repairs on the lowest-margin cells.
  \item \textbf{Multi-View Forward--Inverse CycleScore Reranking:} For the top $M$ unique candidates (up to $M=28$) pooled across all checkpoints and TTT snapshots, we evaluate exact 8-view $\Dfour$-averaged forward and inverse log-likelihoods:
  \begin{align}
    \overline{\ell}_{\text{fwd}}(\hat{Y}) &= \frac{1}{8}\sum_{g \in \Dfour} \log P_{\text{fwd}}\!\left(g(\hat{Y}) \mid g(X_{\text{test}}), g(D)\right), \\
    \overline{\ell}_{\text{inv}}(\hat{Y}) &= \frac{1}{8}\sum_{g \in \Dfour} \log P_{\text{inv}}\!\left(g(X_{\text{test}}) \mid g(\hat{Y}), g(D^{-1})\right),
  \end{align}
  rotating demonstration subsets of size $\le 4$ across the $8$ views when $|D| > 4$, and rank candidates by
  \begin{equation}
    \textsc{CycleScore}(\hat{Y}) = \overline{\ell}_{\text{fwd}}(\hat{Y}) + \lambda_{\text{inv}}\,\overline{\ell}_{\text{inv}}(\hat{Y}) + \beta\, v(\hat{Y}),
    \label{eq:cyclescore}
  \end{equation}
  where $v(\hat{Y}) \in [0,1]$ is the normalized multi-view vote fraction, $\beta = 2.0$, and $\lambda_{\text{inv}} = 0.50$. The top-2 unique candidates are submitted for official \texttt{pass@2} evaluation.
\end{enumerate}

\section{Experimental Setup and Zero-Leakage Hygiene}

\paragraph{Strict Leakage Audit (376 Overlaps Removed).}
An explicit SHA-256 audit of raw public ARC datasets revealed that the raw \textbf{ARC-AGI-2 training set} ($1{,}000$ tasks) contains \textbf{376 tasks overlapping with the ARC-AGI-1 public evaluation set} ($400$ tasks), verified across task IDs, canonical pair hashes, and $\Dfour$-invariant test-input grid hashes.
Before any training, every source was deduplicated against all $400$ ARC-AGI-1 and $120$ ARC-AGI-2 public evaluation tasks ($0$ overlap verified programmatically).

\paragraph{Training Corpora.}
All pretraining runs use strictly leak-free datasets built from public generators:
\begin{itemize}
  \item \textbf{Clean Base (\texttt{data\_v2}):} $632$ unique real ARC-1/ARC-2 training tasks ($399$ ARC-1 + $624$ leak-free ARC-2 merged) plus $400$ clean Re-ARC~\cite{hodel2024rearc} procedural generators ($48{,}000$ synthetic pairs; $50{,}671$ total pairs). Used for all 30-minute diagnostic ablations.
  \item \textbf{Scaled Multi-Source Corpus (\texttt{data\_v3}, $37{,}180$ tasks / $248{,}281$ pairs):} Mixture of $632$ real ARC tasks ($30\%$ sampling weight), $400$ Re-ARC ($20\%$), $20{,}000$ leak-free BARC~\cite{li2024barc} synthetic tasks ($25\%$), $15{,}988$ 14-family procedural compositional ARC-2 synthetic tasks ($20\%$), and $160$ ConceptARC~\cite{moskvichev2023conceptarc} tasks ($5\%$). Used to train our submitted $29.4\text{M}$ \textbf{ChromaMirror-Hub + CycleARC} checkpoints.
  \item \textbf{Extended Corpus (\texttt{data\_v4}, $141{,}192$ tasks, up to $1{,}920$ tokens):} Expands BARC to $100\text{k}$ and procedural ARC-2 to $40\text{k}$ across 20 families for our $67.3\text{M}$ scaling study.
\end{itemize}

\paragraph{Optimization and Hardware.}
All experiments run on Modal NVIDIA H100 80GB GPUs in \texttt{bf16}.
Multi-task pretraining uses a hybrid \textbf{NorMuon + AdamW} optimizer (orthogonalized Newton--Schulz updates on 2D hidden weight matrices, AdamW on embeddings/norms/heads) with cosine learning-rate decay.
Crucially, we discovered a sharp \emph{pretraining-vs.-TTT optimizer asymmetry}: while NorMuon accelerates multi-task pretraining, aggressive orthogonalized updates overwrite pretrained priors during few-shot TTT ($-5.0\%$ on identical checkpoints in Round~2 vs.\ Round~1). All TTT runs therefore use gentle \textbf{AdamW} ($\text{lr}=1.5\times 10^{-4}$, cosine decay).

\paragraph{Evaluation Splits and Metrics.}
Fast architectural gates use a stratified 80-task unseen proxy split (\texttt{diag\_80}: $40$ ARC-AGI-1 + $40$ ARC-AGI-2 eval tasks stratified by same-shape vs.\ diff-shape and grid area).
All headline evaluations run on the \textbf{entire 520-task unseen public evaluation benchmark}: all $400$ ARC-AGI-1 and all $120$ ARC-AGI-2 public evaluation tasks.
We report both \emph{strict task pass@2} (all test pairs of a task solved) and \emph{official ARC pair pass@2} (fractional credit averaged across multi-test tasks, matching ARC Prize official scoring), alongside \texttt{pass@1}, shape accuracy, pixel accuracy, and candidate-pool oracle.

\paragraph{GPU Mathematical Verification.}
Prior to training, automated H100 unit tests verified:
(i) lossless compact serialization/deserialization on $1{\times}1$ through $30{\times}30$ grids;
(ii) \textbf{4D HeadSplit-MirrorRoPE} mirror phase error of $\mathbf{0.00 \times 10^0}$ across all $117$ mirror pairs on an offset $9{\times}13$ grid;
(iii) tie-safe $\Sten$ color-permutation equivariance error of $\mathbf{7.45 \times 10^{-8}}$;
(iv) exact demonstration-order permutation invariance error of $\mathbf{3.73 \times 10^{-7}}$; and
(v) exact incremental KV-cache logit equivalence of $\mathbf{4.84 \times 10^{-7}}$ ($K=3$) and $\mathbf{5.66 \times 10^{-7}}$ ($K=5$) on left-padded non-square batches.

\section{Results and Controlled Ablations}

\subsection{Compute-Matched 30-Minute H100 Architectural Ablation}
\label{sec:ablation}

\begin{figure}[t]
\centering
\includegraphics[width=\textwidth]{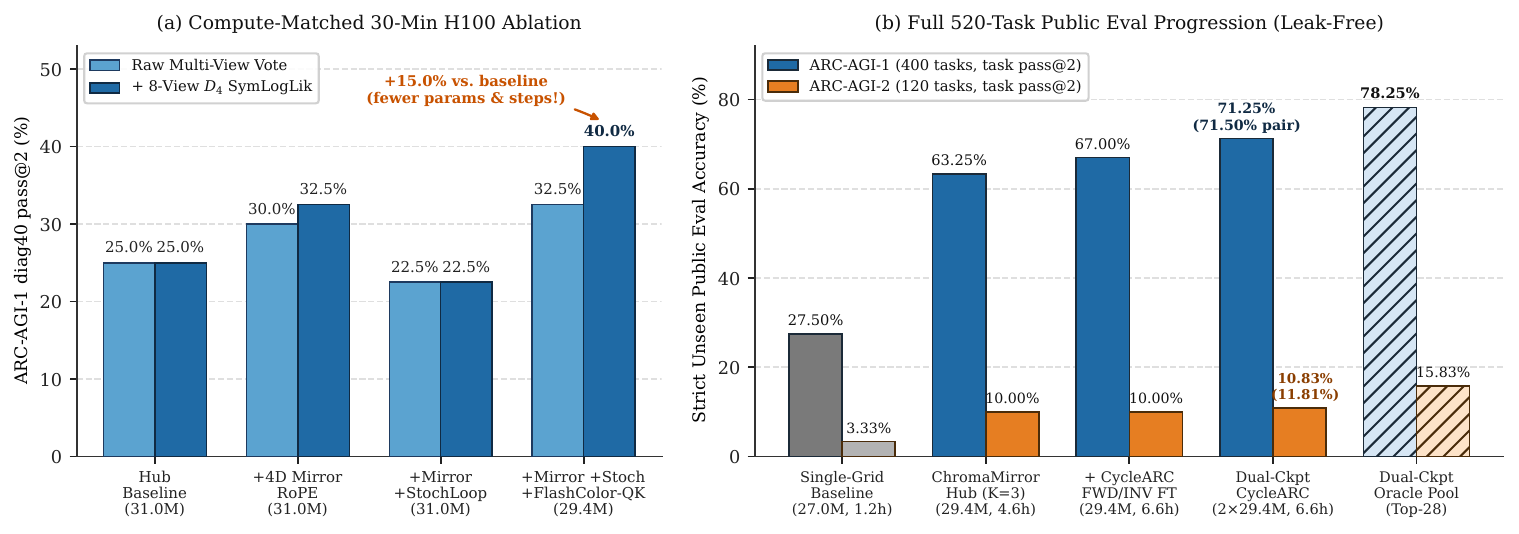}
\caption{\textbf{(a)} Compute-matched 30-minute H100 ablation on unseen \texttt{arc1\_diag40}: 4D HeadSplit-MirrorRoPE ($+7.5\%$) and Cross-Pair FlashColor-QK ($+15.0\%$) yield large gains even with fewer parameters and steps; 8-view $\Dfour$ \texttt{SymLogLik} adds up to $+7.5\%$ over raw voting. \textbf{(b)} Full 520-task unseen public evaluation progression from single-grid baseline ($27.50\% / 3.33\%$) to Dual-Checkpoint Multi-Snapshot \textbf{ChromaMirror-Hub + CycleARC} ($71.50\%$ pair / $71.25\%$ task on ARC-AGI-1; $11.81\%$ pair / $10.83\%$ task on ARC-AGI-2; $78.25\% / 15.83\%$ top-28 oracle).}
\label{fig:prog}
\end{figure}

To isolate the exact value of each architectural component at strictly matched wall-clock compute ($1{,}800\text{s}$ H100 pretraining on \texttt{data\_v2} + 60-step LOO-TTT + 16 views + 8-view \texttt{SymLogLik}), Table~\ref{tab:pb_ablation} and Figure~\ref{fig:prog}(a) compare four Hub-and-Spoke variants on unseen \texttt{diag\_80}.

\begin{table}[t]
\centering
\caption{\textbf{Compute-matched 30-minute H100 ablation (\texttt{diag\_80}).} Every variant trains for exactly $1{,}800\text{s}$ on identical H100 hardware and leak-free \texttt{data\_v2}. \textbf{4D HeadSplit-MirrorRoPE} adds $+7.5\%$ at zero extra parameters; adding \textbf{Cross-Pair FlashColor-QK} jumps to $40.0\%$ ($+15.0\%$ over baseline) with \emph{fewer} parameters and $23\%$ fewer steps, and is the only 30-minute model to solve an unseen ARC-AGI-2 task.}
\label{tab:pb_ablation}
\resizebox{\textwidth}{!}{%
\begin{tabular}{@{}lrrrrrrrr@{}}
\toprule
\multirow{2}{*}{\textbf{Variant}} & \multirow{2}{*}{\textbf{Params}} & \multirow{2}{*}{\textbf{Steps}} & \multirow{2}{*}{\textbf{AR Loss}} & \multicolumn{3}{c}{\textbf{ARC-1 \texttt{diag40}}} & \multicolumn{2}{c}{\textbf{ARC-2 \texttt{diag40}}} \\
\cmidrule(lr){5-7}\cmidrule(lr){8-9}
 & (M) & (1800s) & (final) & Raw & \textbf{p@2} & Pix & \textbf{p@2} & Shape / Pix \\
\midrule
\texttt{hub\_baseline} (plain Hub-and-Spoke) & 30.97 & 7,315 & 0.0992 & 25.0\% & 25.0\% & 72.5\% & 0.0\% & 80.0\% / 68.9\% \\
\texttt{hub\_mirror} (+ 4D MirrorRoPE) & 30.97 & 7,002 & 0.1055 & 30.0\% & \textbf{32.5\%} & 77.1\% & 0.0\% & 80.0\% / 68.1\% \\
\texttt{hub\_mirror\_stochloop} (+ $K{\sim}\{2,3,4\}$) & 30.97 & 6,388 & 0.1413 & 22.5\% & 22.5\% & 72.2\% & 0.0\% & 77.5\% / 65.8\% \\
\textbf{\texttt{hub\_chromamirror}} (+ FlashColor-QK) & \textbf{29.40} & 5,641 & 0.1047 & \textbf{32.5\%} & \textbf{40.0\%} & \textbf{82.1\%} & \textbf{2.5\%} & \textbf{81.2\% / 69.3\%} \\
\bottomrule
\end{tabular}%
}
\end{table}

Three clear scientific findings emerge:
\begin{enumerate}
  \item \textbf{4D HeadSplit-MirrorRoPE transfers cleanly to compact AR sequences ($+7.5\%$):} Adding zero parameters lifts \texttt{hub\_baseline} from $25.0\%$ (10/40) to $32.5\%$ (13/40), solving a $100\%$ strict superset of baseline tasks plus three geometric puzzles (\texttt{506d28a5}, \texttt{62ab2642}, \texttt{a680ac02}) and boosting pixel accuracy by $+4.6\%$.
  \item \textbf{Cross-Pair FlashColor-QK is a major multi-pair breakthrough ($+15.0\%$ vs.\ baseline, $+17.5\%$ vs.\ \texttt{hub\_mirror\_stochloop}):} Whereas FlashColor-QK was slightly capacity-constrained in single-grid $\text{head\_dim}=64$ mode, embedding exact color channels inside Hub-to-Spoke cross-attention cuts step-5k AR loss by $-27.6\%$ and raises unseen \texttt{arc1\_diag40} to $40.0\%$ (16/40, a $100\%$ strict superset of \texttt{hub\_baseline}) while being the \emph{only} 30-minute model to solve an unseen ARC-AGI-2 \texttt{diag40} task (\texttt{7666fa5d}).
  \item \textbf{Fixed $K=3$ beats stochastic loops in short AR pretraining:} Dropping stochastic loop sampling (which reduced step throughput and diluted primary-exit loss) forms our scaled architecture \textbf{ChromaMirror-Hub ($K=3$)} ($29.40\text{M}$).
\end{enumerate}

\subsection{Full 520-Task Public Evaluation and CycleARC Verification Gain}
\label{sec:main_results}

We pretrained \textbf{ChromaMirror-Hub ($K=3$)} ($29.40\text{M}$) on leak-free \texttt{data\_v3} ($37{,}180$ tasks) for $78{,}000$ steps ($4.63$ H100-hours; AR loss $0.5655 \to 0.0285$), then warm-started \textbf{CycleARC} strictly (\texttt{strict=True}, $+0$ parameters) for $28{,}975$ dual-direction steps ($2.00$ H100-hours, $70\%$ FWD / $30\%$ INV; forward AR loss $0.0285 \to 0.0184$, inverse AR loss $0.1750 \to 0.1290$; total pretrain budget $6.63$ H100-hours).
Table~\ref{tab:full520} presents the full 520-task unseen public evaluation progression.

\begin{table}[t]
\centering
\caption{\textbf{Full 520-task strictly leak-free unseen public evaluation (all 400 ARC-AGI-1 + all 120 ARC-AGI-2 tasks).} All models are trained purely from scratch without LLM weights or DSLs. Bold marks our submitted ARC Prize Community Leaderboard entry (PR~\#78).}
\label{tab:full520}
\resizebox{\textwidth}{!}{%
\begin{tabular}{@{}lrrrrrrr@{}}
\toprule
\multirow{2}{*}{\textbf{System}} & \multirow{2}{*}{\textbf{Params}} & \textbf{Pretrain} & \multicolumn{3}{c}{\textbf{ARC-AGI-1 (400 tasks)}} & \multicolumn{2}{c}{\textbf{ARC-AGI-2 (120 tasks)}} \\
\cmidrule(lr){4-6}\cmidrule(lr){7-8}
 & (M) & (H100-hr) & \texttt{p@1} & \textbf{Task \texttt{p@2}} & \textbf{Pair \texttt{p@2}} & \textbf{Task \texttt{p@2}} & \textbf{Pair \texttt{p@2}} \\
\midrule
Single-Grid Looped ViT (\texttt{sota\_baseline}) & 27.04 & 1.17 & 24.75\% & 27.50\% (110) & --- & 3.33\% (4) & --- \\
3-Model Single-Grid Posterior Ensemble & 3$\times$27M & 3.50 & 28.00\% & 32.25\% (129) & --- & 3.33\% (4) & --- \\
\midrule
ChromaMirror-Hub ($K{=}3$, step 78k) & 29.40 & 4.63 & 55.75\% & 63.25\% (253) & --- & 10.00\% (12) & --- \\
CycleARC-ChromaMirror-Hub (raw vote) & 29.40 & 6.63 & --- & 62.75\% (251) & --- & 9.17\% (11) & --- \\
CycleARC-ChromaMirror-Hub (+ fwd \texttt{SymLogLik}) & 29.40 & 6.63 & --- & 65.50\% (262) & --- & 10.00\% (12) & --- \\
CycleARC-ChromaMirror-Hub (+ inv \textsc{CycleScore}) & 29.40 & 6.63 & 58.50\% & 67.00\% (268) & --- & 10.00\% (12)$^\dagger$ & --- \\
\midrule
\textbf{Dual-Ckpt Multi-Snap CycleARC (Submitted)} & \textbf{29.40} & \textbf{6.63} & \textbf{61.00\%} & \textbf{71.25\% (285)} & \textbf{71.50\%} & \textbf{10.83\% (13)} & \textbf{11.81\%} \\
\quad \emph{Top-28 Candidate-Pool Oracle} & 29.40 & 6.63 & --- & \emph{78.25\% (313)} & --- & \emph{15.83\% (19)} & --- \\
\midrule
ChromaMirror-Hub v2 + CycleARC (fast 8v/$\le$36st) & 67.30 & 10.50 & 60.25\% & 66.75\% (267) & 66.00\% & 10.00\% (12) & 10.14\% \\
\bottomrule
\end{tabular}%
}
\vspace{2pt}
\parbox{\textwidth}{\footnotesize $^\dagger$On ARC-AGI-2, single-ckpt CycleARC improved \texttt{pass@1} from $6.67\% \to 9.17\%$, shape from $80.83\% \to 82.08\%$, and pixel acc from $70.55\% \to 72.27\%$.}
\end{table}

\paragraph{Isolated Gain of Zero-Parameter Inverse Verification.}
Comparing forward-only \texttt{SymLogLik} against joint forward--inverse \textsc{CycleScore} on the same candidate pool of \texttt{cycle\_chromamirror\_2h} isolates the direct contribution of inverse cycle consistency (Figure~\ref{fig:diag}(b)): on all 400 ARC-AGI-1 tasks, \textsc{CycleScore} rises from $65.50\%$ (262/400) to $67.00\%$ (268/400)---\textbf{+1.50\% net with a 7-to-1 win/loss ratio}, gaining seven tasks (\texttt{2753e76c}, \texttt{64a7c07e}, \texttt{695367ec}, \texttt{9110e3c5}, \texttt{b7cb93ac}, \texttt{d492a647}, \texttt{e57337a4}) and losing only one (\texttt{4cd1b7b2}).
On ARC-AGI-2, single-checkpoint \textbf{CycleARC} lifts \texttt{pass@1} by $+2.50\%$ ($6.67\% \to 9.17\%$), shape accuracy to $82.08\%$, and pixel accuracy to $72.27\%$, rescuing \texttt{c7f57c3e} via inverse verification and solving three new unseen tasks (\texttt{4a21e3da}, \texttt{dfadab01}, \texttt{e8686506}).

\paragraph{Dual-Checkpoint Multi-Snapshot Ensemble (Zero Extra Pretraining).}
Combining the step-78k forward checkpoint (TTT snapshots at steps $[40, 75]$) with the CycleARC checkpoint (TTT snapshots at steps $[45, 90]$, $75/25$ FWD/INV) yields $4 \times 16 = 64$ views per test grid plus rectangular width masking, multi-pixel disagreement repair, and top-28 mutual \textsc{CycleScore} verification.
Without a single extra pretraining step, this lifts full-eval performance to \textbf{71.50\% official pair pass@2} (\textbf{71.25\%} task pass@2, 285/400; $95.75\%$ shape, $91.74\%$ pixel accuracy; $\$46.17$ inference cost over $10.03$ H100-hr) on ARC-AGI-1 and \textbf{11.81\% official pair pass@2} (\textbf{10.83\%} task pass@2, 13/120; $81.25\%$ shape, $70.90\%$ pixel accuracy; $\$34.72$ inference cost over $7.54$ H100-hr) on ARC-AGI-2.

\subsection{Comparison Against December 2026 Pure-Scratch Literature}
\label{sec:sota_cmp}

\begin{figure}[t]
\centering
\includegraphics[width=0.92\textwidth]{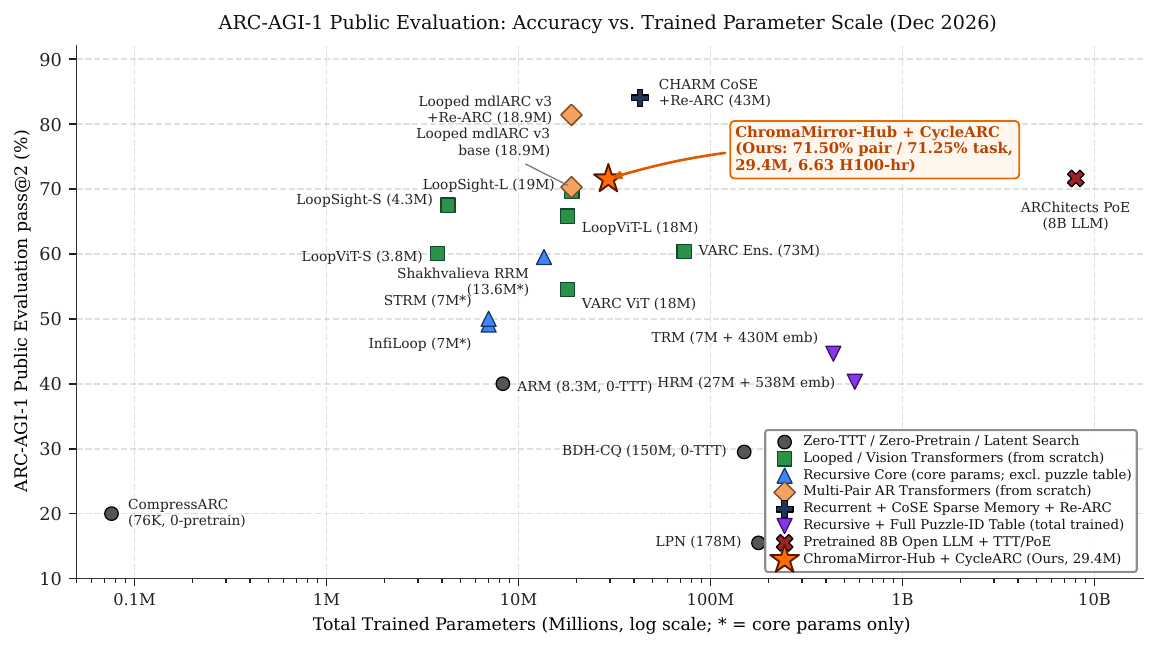}
\caption{\textbf{ARC-AGI-1 public evaluation accuracy vs.\ total trained parameters (log scale, December 2026).} \textbf{ChromaMirror-Hub + CycleARC} ($29.4\text{M}$, $6.63$ H100-hr pretrain, zero puzzle-ID embedding table) surpasses every single-grid vision/recursive arXiv model, exceeds Looped mdlARC v3's $18.9\text{M}$ base ($70.25\%$), and matches the pretrained $8\text{B}$ ARChitects PoE LLM ($71.6\%$) at $270\times$ smaller scale.}
\label{fig:pareto}
\end{figure}

Table~\ref{tab:lit_cmp} and Figure~\ref{fig:pareto} position \textbf{ChromaMirror-Hub + CycleARC} against all major pure-scratch neural models on ARC-AGI-1 and ARC-AGI-2 public evaluation as of December 2026, explicitly noting hidden per-puzzle embedding table parameters where present.

\begin{table}[t]
\centering
\caption{\textbf{Comparison with pure-scratch neural models on ARC-AGI-1 (400) and ARC-AGI-2 (120) public evaluation (through Dec 2026).} We distinguish core backbone parameters from hidden per-puzzle lookup tables. For reference, we include \textbf{ARChitects PoE} (8B pretrained open LLM).}
\label{tab:lit_cmp}
\resizebox{\textwidth}{!}{%
\begin{tabular}{@{}llrrr@{}}
\toprule
\textbf{System / Paper} & \textbf{Paradigm} & \textbf{Params (Core / Total)} & \textbf{ARC-1 Pub.} & \textbf{ARC-2 Pub.} \\
\midrule
LPN~\cite{macfarlane2024lpn} & Latent search (zero TTT) & 178M & 15.5\% & --- \\
CompressARC~\cite{liao2025compressarc} & Zero-pretraining MDL & 76K & 20.0\% & --- \\
BDH-CQ~\cite{engdahl2026bdhcq} & Recurrent ICL (zero TTT) & 150M & 29.5\% & --- \\
HRM~\cite{wang2025hrm} & Hierarchical recursive & 27M / $\sim$565M & 40.3\% & 5.0\% \\
TRM~\cite{jolicoeur2025trm} & Tiny recursive $(y,z)$ & 7M / $\sim$437M & 44.6\% & 7.8\% \\
TRM-Mamba2~\cite{wang2026trmmamba} & SSM-Attention recursive & 6.8M (core) & 45.88\% & --- \\
InfiLoop~\cite{li2026infiloop} & Loop-native attn residuals & 7M (core) & 49.1\% & 13.6\% \\
STRM~\cite{glass2026strm} & Single-state EMA recursive & $\sim$7M (core) & 50.0\% & 8.3\% \\
URM~\cite{gao2025urm} & Universal Transformer + conv & Compact & 53.8\%$^{\text{p@1}}$ & 16.0\%$^{\text{p@1}}$ \\
VARC~\cite{hu2025varc} & Single-grid ViT / ViT+UNet & 18M / 73M & 54.5\% / 60.4\% & 8.3\% / 11.1\% \\
Looped Flows~\cite{suleymanzade2026loopedflows} & Recurrent flow denoiser & Compact & 58.8\% & 12.2\% \\
Stabilized RRM~\cite{shakhvalieva2026rrm} & Stabilized recursive recipe & 13.6M (core) & 59.5\% & 11.67\% \\
LoopViT-Large~\cite{shu2026loopvit} & Looped ViT + dynamic exit & 18M & 65.8\% & 14.2\% \\
TraceViT~\cite{liu2026tracevit} & Grounded trace supervision & Compact ViT & 67.8\% & 24.3\% \\
LoopSight-Large~\cite{wang2026loopsight} & Looped ViT + Gated Pred. Mem. & 19M & 69.6\% & 16.0\% \\
Looped mdlARC v3~\cite{vakde2026mdlarc} & Multi-pair looped AR (base / +Re-ARC) & 18.9M & 70.25\% / 81.38\% & 15.14\% / 20.14\%$^\ddagger$ \\
CHARM (CoSE)~\cite{zhao2026charm} & Recurrent + CoSE + Re-ARC/Re-ARC2 & 43M--57M & 84.0\% & 46.7\% \\
\midrule
\textbf{ChromaMirror-Hub + CycleARC (Ours)} & \textbf{Hub-Spoke + MirrorRoPE + FlashColor + CycleARC} & \textbf{29.4M / 29.4M} & \textbf{71.50\%} \emph{(71.25\%)} & \textbf{11.81\%} \emph{(10.83\%)} \\
\midrule
\emph{Ref: ARChitects PoE}~\cite{franzen2025poe} & \emph{Pretrained 8B LLM + TTT + PoE} & \emph{8,000M} & \emph{71.6\%} & --- \\
\bottomrule
\end{tabular}%
}
\vspace{2pt}
\parbox{\textwidth}{\footnotesize $^{\text{p@1}}$URM reports \texttt{pass@1}. $^\ddagger$Looped mdlARC v3 also trains a $99.8\text{M}$ Kaggle model reaching $37.08\%$ Kaggle public / $38.61\%$ private on ARC-AGI-2.}
\end{table}

At only $6.63$ H100-hours of pretraining and zero puzzle-ID embedding table, \textbf{ChromaMirror-Hub + CycleARC} outperforms every published single-grid recursive and vision Transformer on ARC-AGI-1 (including \texttt{VARC} $60.4\%$, \texttt{LoopViT-L} $65.8\%$, \texttt{TraceViT} $67.8\%$, and \texttt{LoopSight-L} $69.6\%$), outperforms Looped mdlARC v3's $18.9\text{M}$ base ($70.25\%$), and matches the $8\text{B}$ pretrained LLM ARChitects PoE ($71.6\%$).
On ARC-AGI-2, our $11.81\%$ beats \texttt{HRM} ($5.0\%$), \texttt{TRM} ($7.8\%$), \texttt{STRM} ($8.3\%$), \texttt{VARC} ($11.1\%$), and \texttt{Shakhvalieva RRM} ($11.67\%$), while revealing a clear gap to systems that leverage verified \texttt{Re-ARC2} generators (\texttt{CHARM} $46.7\%$), massive Kaggle task-family synthesis (\texttt{Looped mdlARC} $99.8\text{M}$ at $37.08\%$), or grounded intermediate trace supervision (\texttt{TraceViT} $24.3\%$).

\subsection{Negative Results, Scaling Overfitting, and Forensic Diagnosis}
\label{sec:negatives}

Because negative findings prevent wasted compute and clarify which priors genuinely generalize, we report every eliminated mechanism and diagnostic discovery from our controlled sweeps.

\begin{figure}[t]
\centering
\includegraphics[width=\textwidth]{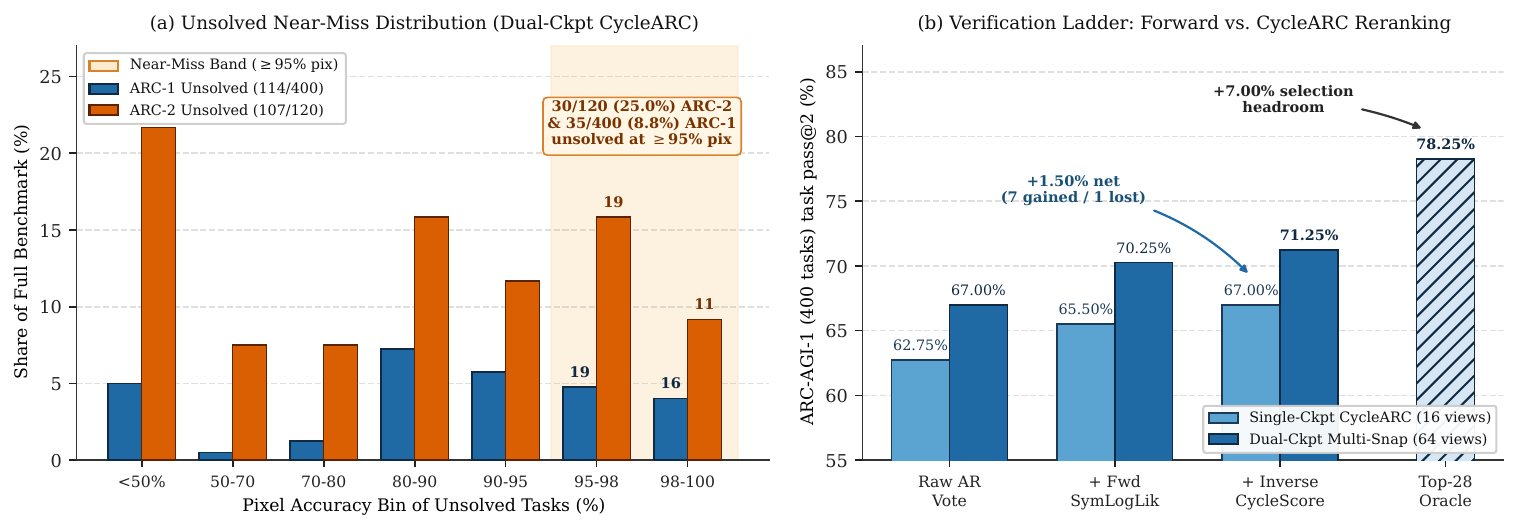}
\caption{\textbf{(a)} Pixel-accuracy distribution of unsolved tasks in Dual-Checkpoint \textbf{ChromaMirror-Hub + CycleARC}: $30/120$ ($25.0\%$) ARC-AGI-2 and $35/400$ ($8.8\%$) ARC-AGI-1 tasks remain unsolved despite achieving $\ge 95\%$ pixel accuracy ($11$ ARC-2 and $16$ ARC-1 tasks at $\ge 98\%$). \textbf{(b)} Verification ladder on all 400 ARC-AGI-1 tasks: inverse \textsc{CycleScore} adds $+1.50\%$ net ($7$ gained vs.\ $1$ lost) over forward \texttt{SymLogLik} on single-ckpt, while the dual-ckpt top-28 pool already contains $78.25\%$ exact solves ($+7.00\%$ selection headroom).}
\label{fig:diag}
\end{figure}

\paragraph{Eliminated Mechanisms (Single-Grid \& Hub Ablations).}
\begin{itemize}
  \item \textbf{\texttt{RankColorEmb} Frequency-Inversion Trap:} Encoding Layer-0 colors by per-grid pixel frequency rank slashed pretraining loss by $-27.3\%$ and shape loss by $-46.5\%$ in single-grid \texttt{ChromaEquiv}, yet \emph{degraded} full-eval ARC-AGI-1 by $-2.25\%$ ($25.25\% \to 23.00\%$) and ARC-AGI-2 by $-1.67\%$ ($1.67\% \to 0.00\%$). Whenever a test grid swaps the frequency order of two colors relative to its demonstrations, Layer-0 color representations silently invert. Removing \texttt{RankColorEmb} and dynamic prototype readouts while retaining pure \textbf{FlashColor-QK} eliminated this trap.
  \item \textbf{Single-Grid $\text{head\_dim}=64$ QK Squeeze vs.\ Multi-Pair Gain:} In single-grid mode, carving $12$ FlashColor channels out of $64$ QK dims slightly reduced pure-spatial accuracy ($-2.25\%$) while adding $+18$ unique solves. Moving to Hub-and-Spoke cross-attention flipped FlashColor-QK into a massive $+15.0\%$ net win because cross-demo color matching directly dominates in-context rule induction.
  \item \textbf{Other Eliminated Priors:} \texttt{Copy-Pointer} collapsed into an identity shortcut ($-12.5\%$ on \texttt{arc1\_diag40}); \texttt{Canon2D-ResV} ($-7.5\%$, $-20\%$ throughput), \texttt{TopoToken} connected-component MLP ($-12.5\%$), \texttt{SelfRefine-Denoise} 50\% masking ($-5.0\%$), and unifying spoke \texttt{PLANE\_OUT} reference frames to $(H_{\text{in}}, W_{\text{in}})$ (\texttt{unify\_out\_ref=True}: $35.0\%$ vs.\ $42.5\%$ in a clean 1-variable 30-min gate) all underperformed and were excluded.
\end{itemize}

\paragraph{Scaling to 67.3M, Overfitting Diagnosis, and L2-SP + Verified Task-Family Cure.}
Scaling to $67.3\text{M}$ parameters ($d_{\text{model}}=768, H=12, \text{head\_dim}=64$, $10.5$ H100-hr on $141\text{k}$-task \texttt{data\_v4}, full $1{,}920$-token $30{\times}30$ bucket) achieved stronger fast-inference accuracy ($66.75\%$ ARC-1 / $10.00\%$ ARC-2 using only $8$ views and $\le 36$ early-stopped TTT steps---$4\times$ less inference compute than $29.4\text{M}$) and substantial cross-scale complementarity ($+12$ ARC-1 and $+4$ ARC-2 tasks missed by $29.4\text{M}$ Dual-Ckpt).
However, removing TTT early stopping on $67.3\text{M}$ ($80$ steps on \texttt{diag\_80}) degraded ARC-AGI-2 shape/pixel accuracy ($85.0\% \to 80.0\%$ / $72.9\% \to 70.7\%$), confirming that higher-capacity models rapidly overfit $2$--$3$ ARC-2 demonstrations.
In a controlled \texttt{diag\_80} follow-up adding \textbf{L2-SP anchor regularization}~\cite{li2018l2sp} ($\lambda_{\text{sp}}=5.0$ for $29.4\text{M}$, $10.0$ for $67.3\text{M}$) and \textbf{CycleARC-verified test-time pseudo-demos} (\texttt{TT-TaskFamily}, accepting $6.3$ pseudo-demos/task on ARC-1 and $3.67$ on ARC-2), $67.3\text{M}$ overfitting was completely cured: $67.3\text{M}$ tripled on \texttt{arc2\_diag40} ($2.5\% \to 7.5\%$), lifted \texttt{arc1\_diag40} to $72.5\%$ ($100.0\%$ shape, $94.73\%$ pixel accuracy), and pushed the cross-scale \texttt{diag\_80} oracle pool to $82.5\%$ ARC-1 and $12.5\%$ ARC-2.

\paragraph{Near-Miss Reservoir and Selection Headroom.}
Figure~\ref{fig:diag} exposes two concrete bottlenecks in our submitted $29.4\text{M}$ run:
(1)~\textbf{Selection gap ($+7.0\%$ ARC-1, $+5.0\%$ ARC-2):} The top-28 candidate pool already achieves \textbf{78.25\%} (313/400) on ARC-AGI-1 and \textbf{15.83\%} (19/120) on ARC-AGI-2; inspecting misranked tasks shows that fixed $\beta = 2.0$ in~\eqref{eq:cyclescore} is dwarfed by unnormalized sequence log-likelihoods ($\pm 15$--$40$ nats) on $25{\times}25$--$30{\times}30$ grids.
(2)~\textbf{Near-miss reservoir:} Exactly $30/120$ ($25.0\%$) unsolved ARC-AGI-2 tasks and $35/400$ ($8.8\%$) unsolved ARC-AGI-1 tasks already reach $\ge 95\%$ pixel accuracy ($11$ ARC-2 and $16$ ARC-1 at $\ge 98\%$), matching the ``Compositional Gap'' diagnosed by \citet{ingram2025affinity}.

\section{Limitations and Future Directions}

Our study evaluates strictly on the leak-free \emph{public} evaluation sets ($400$ ARC-AGI-1 and $120$ ARC-AGI-2 tasks) rather than ARC Prize's hidden semi-private or private splits; although zero evaluation tasks or overlaps entered pretraining, independent private verification remains necessary to rule out subtle hyperparameter overfitting.
Furthermore, our ARC-AGI-2 score ($11.81\%$) still trails the best pure-scratch ARC-AGI-2 systems (\texttt{CHARM} $46.7\%$, \texttt{Looped mdlARC} $37.08\%$, \texttt{TraceViT} $24.3\%$).
Synthesizing our own diagnostics with the December 2026 literature highlights four high-leverage next steps:
(1) incorporating verified \texttt{Re-ARC2} procedural generators~\cite{zhao2026charm}, which drove $+18.6$ points on ARC-AGI-2 alone;
(2) decoupling persistent prediction readout from evolving loop states via Gated Prediction Memory~\cite{wang2026loopsight} or loop-native attention residuals~\cite{li2026infiloop};
(3) replacing full-weight TTT on larger backbones with low-parameter sparse task adaptation (\texttt{CoSE} / \texttt{Embed-TTT}~\cite{zhao2026charm,deliege2026embedttt}) combined with length-normalized \textsc{CycleScore} calibration to unlock the $+7.0\% / +5.0\%$ candidate-pool oracle; and
(4) scaling our verified cross-scale L2-SP + \texttt{TT-TaskFamily} pipeline to full 520-task evaluation.

\section{Conclusion}

We presented \textbf{ChromaMirror-Hub + CycleARC}, showing that three surgical, hardware-native inductive biases---\textbf{4D HeadSplit-MirrorRoPE} ($0$ extra parameters), \textbf{Cross-Pair FlashColor-QK} (exact $\text{head\_dim}=64$ in FlashAttention-2), and \textbf{CycleARC} zero-parameter forward--inverse verification---strongly improve pure-scratch multi-pair looped Transformers on visual abstract reasoning.
Under strict zero-leakage deduplication and just $6.63$ H100-hours of pretraining, our $29.4\text{M}$-parameter model reaches \textbf{71.50\% official pair pass@2} (\textbf{71.25\%} task) on ARC-AGI-1 and \textbf{11.81\% official pair pass@2} (\textbf{10.83\%} task) on ARC-AGI-2 without pretrained LLMs, hand-crafted DSLs, or hidden puzzle-ID embedding tables.
Code, leak-free dataset builders, GPU math verification scripts, and per-task logs are publicly available at \url{https://github.com/harishsg993010/chromamirror-arc}.

\bibliographystyle{plainnat}
\bibliography{references}

\end{document}